\documentclass[11pt,letterpaper]{article}
\usepackage[T1]{fontenc}
\usepackage{times}
\usepackage[letterpaper,margin=1in]{geometry}
\usepackage{graphicx,booktabs,amsmath,amssymb,amsthm}
\usepackage[numbers,square,sort&compress]{natbib}
\usepackage[hyphens]{url}
\usepackage{xcolor}
\definecolor{preprintblue}{rgb}{0,0,0.6}
\usepackage[colorlinks=true,allcolors=preprintblue]{hyperref}
\hypersetup{pdftitle={Auditing the Value of Replay Preferences for Tool Routing in Language Agents}}
\date{}

\newtheorem{theorem}{Theorem}
\newcommand{\E}{\mathbb E}
\newcommand{\Prb}{\mathbb P}
\newcommand{\ind}{\mathbf 1}
\newcommand{\cost}{\mathcal C}

\newcommand{\qa}{Qwen3-\allowbreak{}30B-\allowbreak{}A3B-\allowbreak{}Instruct}
\newcommand{\qb}{Qwen3-\allowbreak{}4B-\allowbreak{}Instruct}
\newcommand{\la}{Llama-\allowbreak{}4-\allowbreak{}Maverick-\allowbreak{}17B-\allowbreak{}128E-\allowbreak{}Instruct}
\newcommand{\lb}{Llama-\allowbreak{}4-\allowbreak{}Scout-\allowbreak{}17B-\allowbreak{}16E-\allowbreak{}Instruct}
\newcommand{\qafull}{Qwen3-\allowbreak{}30B-\allowbreak{}A3B-\allowbreak{}Instruct-\allowbreak{}2507}
\newcommand{\qbfull}{Qwen3-\allowbreak{}4B-\allowbreak{}Instruct-\allowbreak{}2507}
\newcommand{\lafull}{\la-\allowbreak{}FP8}

\title{Auditing the Value of Replay Preferences\\for Tool Routing in Language Agents}
\author{%
  Yunhe Li\textsuperscript{1,*}\qquad
  Mengzhe Ruan\textsuperscript{2,*}\qquad
  Hao Shi\textsuperscript{3,*}\qquad
  Linqi Song\textsuperscript{1,\textdagger}\\[0.35em]
  {\normalsize
    \textsuperscript{1}\,CityU HK\qquad
    \textsuperscript{2}\,Ant Group\qquad
    \textsuperscript{3}\,THU}%
}
\newcommand{\preprintauthornotes}{%
  \begingroup
  \renewcommand{\thefootnote}{}%
  \footnotetext[0]{%
    \textsuperscript{*}\,Equal contribution.\quad
    \textsuperscript{\textdagger}\,Corresponding author.%
  }%
  \endgroup
}
\hypersetup{pdfauthor={Yunhe Li, Mengzhe Ruan, Hao Shi, Linqi Song}}

\begin{document}
\maketitle
\preprintauthornotes
\begin{abstract}
Replay can compare the tool calls that two routers propose, whereas a language agent observes a live outcome only for the call it executes. Following replay can reduce task success even when it ranks the routers correctly overall. We estimate the gain over uniform choice or either fixed router from one randomized call and one terminal outcome per request. For our estimator, a summary preserves full-history precision exactly when it identifies the unordered pair wherever replay and the baseline assign different probabilities to the calls. The agent can then sample uniformly from the pair and the auditor can recover the preference later. We derive the optimal sampling probabilities for other summaries. With a deterministic summary and known frequencies for finitely many request types, we also minimize worst-case variance over fixed designs and regular unbiased estimators. We masked archived tool menus at equal rates and lost precision only when several pairs remained possible. In our two-stage experiment, we estimated a gain using historical state frequencies. The first action increased visits to states where the alternative was more likely to succeed, yielding a net loss.
\end{abstract}

\section{Introduction}

A language agent often has several ways to act on the same request. Two routers may propose different tool calls, and an evaluator can replay the alternatives from a saved state to recommend one of them. The live agent executes a single call and continues from the resulting state. We ask how much following the recommendation changes task success relative to choosing a proposal at random or using the same router on every request. We compare these policies on the same incoming requests.

\citet{crr} use counterfactual rollout replay to derive step-level rewards from differences in return between alternative branches. A replayed action can produce the expected reply even when its effect on the underlying state differs from live execution \citep{appworld}. \citet*{jia2025} connect outcome supervision to policy learning and show how a policy's advantage function can supply a process reward. We use the difference in action values under a common continuation policy to evaluate a rule fixed in advance. A correct preference increases expected success over uniform choice by half the absolute difference in the actions' live success probabilities. We estimate the average gain over each baseline by randomizing the action and observing its terminal outcome. The baseline determines which disagreements enter the comparison. On a tie, replay and uniform choice assign equal probability to both proposals. The same tie can yield a gain or loss relative to a fixed router, which always selects its own proposal.

The auditor must decide what to tell the worker before it chooses an action. A service might send the ordered list of available tools (the menu). To issue a JSON-RPC call, the worker needs a method name \citep{rpc}. We call a summary lossless if the best design using it matches the minimum variance of our estimator under full history at the same sample size. Theorem~\ref{thm:lossless-summary} characterizes lossless summaries through the candidate pairs that share each message. If the routers disagree on a request with nonzero comparison weight, its message must identify the unordered pair of proposed actions. The worker can then choose uniformly between them. We recover the preference label and each proposal's source when we score the outcome. If one message covers several pairs, the worker may sample an action neither router proposed on the current request. Calls to the same function can represent distinct actions if their arguments affect the outcome. If the worker chooses a router directly, it can randomize between $A$ and $B$ before either router produces a tool call.

\begin{figure}[!t]
\centering
\includegraphics[width=0.90\linewidth]{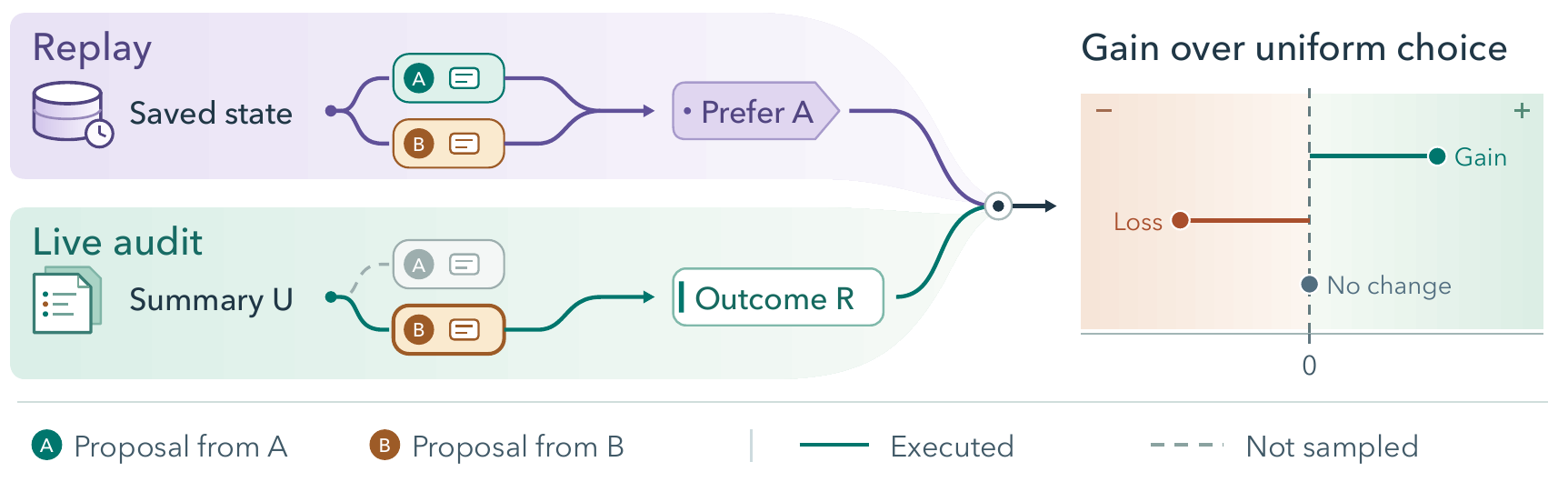}
\caption{A one-outcome audit of replay gain over uniform choice. The worker samples an action before the auditor recovers the replay label.}
\label{fig:overview}
\end{figure}

We can recover the correct overall model ranking even when every recommendation is wrong. Suppose two requests occur equally often. The first router's live advantage is $+0.9$ on one and $-0.1$ on the other. Replay assigns the same advantages to the opposite requests. Both environments rank the first router higher by $+0.4$ on average. Replay selects the lower-value action on both requests, so its mean success probability is 25 percentage points below that of uniform choice. The ranking averages over requests and discards which request received each recommendation. The gain from following replay depends on how the labels align with the live advantages.

Earlier routing decisions can change the distribution of histories at later steps. A recommendation with a positive local advantage contributes less to the overall gain when the deployed rule reaches the corresponding history less often. We evaluate each proposal under the same continuation policy, then weight its contribution by the probability that the replay rule reaches the decision. This separates the effect of changing an action from the effect of changing which histories the agent visits.

The primary contributions of our work are summarized as follows:
\begin{itemize}
\item \textbf{Lossless summaries.} For our estimator to match full-history precision, the worker must identify the unordered pair on disagreements with nonzero comparison weight. Uniform sampling then suffices, and the auditor can recover the preference later.
\item \textbf{Optimal sampling.} We derive the optimal sampling probabilities for any summary. For deterministic summaries in the finite model, our design and estimator attain the minimum worst-case variance. We quantify the cost of pooling pairs on archived requests at equal masking rates.
\item \textbf{Value of replay preferences.} We derive an exact condition for replay to outperform the better fixed router. Replay can rank the routers correctly yet reduce success relative to uniform choice. We estimate gains over uniform choice and each router from one outcome per request.
\item \textbf{Sequential routing.} We sample one decision per episode to estimate deployed gain. We bound the error from historical visit frequencies and show how it can reverse the sign of the gain.
\end{itemize}

\section{Related Work}
\begingroup
\setlength{\parskip}{0.45\baselineskip plus 1pt minus 1pt}
\noindent\textbf{Replay and action preferences.} \citet{jia2025} show when a policy's advantage function can serve as a process reward. \citet{crr} restore an environment to a saved state and compare returns from alternative actions to assign step-level rewards. \citet{fact} train the FACT critic by executing candidate actions from the same workspace state and following a common continuation policy. They compare the critic's preferred action with a uniform draw from the candidates. For two candidates, we measure the same gain if we use the same success criterion and continuation policy. We fix the replay rule in advance and allow action values to differ between replay and live execution. We use one terminal outcome per request to estimate its gain in task success over uniform choice and each fixed router.

\noindent\textbf{Tool routing across decisions.} BFCL evaluates the function and arguments a model selects \citep{bfcl}, while ToolSandbox, $\tau$-bench and AppWorld also track how calls change the environment \citep{toolsandbox,tau,appworldbenchmark}. \citet{appworld} show that replay can reproduce a tool's reply even when the replayed and live calls leave the database in different states. Switching models at one step can also change which decisions the agent faces later \citep{fork}. \citet{lyu} study the contribution of a single action by varying which model takes that action and which completes the task. \citet{sawarni} evaluate selective review by randomizing whether an agent receives feedback on its proposed call. We randomize between the two proposed actions and follow the same continuation policy after either choice. We apply the performance difference lemma to weight each decision by how often the deployed replay rule reaches it \citep{kakade}.

\noindent\textbf{Sampling for policy comparisons.} \citet{athey} learn policies that account for differences in treatment effects across contexts, and \citet{foster} relate disagreement to the amount of data needed for learning. Analysts can estimate policy values from logged actions and outcomes using inverse probability weighting \citep{ht} and reward models \citep{dudik,wang,jiang}. When comparing two policies, they can also use overlap in action probabilities to improve precision \citep{delta,overlap}. \citet{wan} design exploration policies for evaluation, \citet{augment} supplement existing logs with new samples, and \citet{twophase} use early observations to guide further sampling. \citet[Theorem~3.2]{gupta} derive optimal sampling probabilities for a fixed control variate when the worker sees the full context. If we center the binary outcome at one half, their design samples both proposals equally on active disagreements. We derive the corresponding probabilities when the worker sees only a summary (Theorem~\ref{thm:summary-cost}). \citet{lee} characterize which evaluation weights an analyst must recover from a released log to identify a policy comparison. We allow the auditor to recover the history and replay preference after execution. Our estimator can match full-history precision exactly when the summary identifies the unordered pair on disagreements with nonzero comparison weight (Theorem~\ref{thm:lossless-summary}).
\par\endgroup

\section{The value of a replay preference}
We represent each request by its decision history $X$, including any tool replies. Routers $A$ and $B$ each propose a fixed action for that history. We write $\mu(x,a)$ for the probability of terminal success when we execute $a$ in the live environment $P$ and then follow a common continuation policy. The difference in live action values is $g(x)=\mu(x,A(x))-\mu(x,B(x))$, with mean $\Delta_P=\E_P g(X)$. We compare all policies on the same requests, using $\pi_0$ for the baseline that chooses each proposal with equal probability. We obtain a fixed replay label $s(x)\in\{-1,0,1\}$ by comparing the actions in a restored environment or by querying a frozen predictor. The replay rule $F$ follows $A$ for $+1$, follows $B$ for $-1$, and uses $\pi_0$ for a tie. The deployed rule needs the label before acting, whereas the auditor can later reconstruct it from the pre-action record. If the rule uses random seeds, we either fix them in advance or draw them as in deployment and record them with the request.

\paragraph{Gain criteria.}
We compare expected task success under replay, uniform choice and the better fixed router. We express the gain over each baseline as
\begin{align}
G_0 &= V_P(F)-V_P(\pi_0)=\tfrac12\E_P[s g], \label{eq:gain}\\
G_{\rm best} &= V_P(F)-\max\{V_P(A),V_P(B)\}\notag\\
    &= \tfrac12\{\E_P[s g]-|\Delta_P|\}. \label{eq:best}
\end{align}
A correct preference improves on uniform choice by half the absolute difference between the two live success probabilities. An incorrect preference costs the same amount on that request, and a replay tie contributes zero. Replay outperforms both fixed routers exactly when its gain over uniform choice exceeds half their gap $|\Delta_P|$ in expected success. Under the common continuation policy, $g$ also equals the difference between the two action advantages that can serve as process rewards \citep{jia2025}.

\paragraph{Value of a labeled request.}
Let $M=\E[|g|\ind\{s\ne0\}]$ denote the expected absolute action-value gap contributed by requests with a replay preference. We write $W=\E[|g|\ind\{sg<0\}]$ for the contribution from requests where replay favors the lower-value action. When $M>0$, the identity $2G_0=M-2W$ implies that replay outperforms uniform choice exactly when $W/M<1/2$. To outperform the better fixed router, it must satisfy $M-2W>|\Delta_P|$. Label accuracy gives every labeled request equal weight, although an incorrect choice can cost more on one request than on another. We estimate $M-2W$ directly because separate estimates of its components generally require more information about the conditional rewards.

\paragraph{Observable feedback.}
We sample requests independently from the same distribution. The worker sees a message $U=f(X)$, draws $J$ from $q(\cdot\mid U)$ using fresh randomness, and records its probability and the binary terminal outcome $R$. A randomized message can also use an independent seed $V$, giving $U=f(X,V)$. The auditor then recovers $X$, both proposals and the replay label (Figure~\ref{fig:overview}). We specify how the executor handles every instruction the message permits, including calls to unavailable tools. A function name and a menu slot represent different actions if the executor resolves them differently. We also distinguish calls when their arguments or downstream effects can change the reward.

\section{Information needed to audit a rule}\label{sec:info}
Write $D_a(x)=\ind\{A(x)=a\}-\ind\{B(x)=a\}$ for the difference between the two routers' indicators for action $a$. Each of our three comparisons has the form $\theta_w=\E[w(X)g(X)]$. The weight is $w=s/2$ for $F-\pi_0$, $(s-1)/2$ for $F-A$, and $(s+1)/2$ for $F-B$. Setting $w=1$ gives the gap between the fixed routers. We call the set of requests with the same message a cell. The worker must give $a$ positive probability if $wD_a\ne0$ has positive probability in that cell. A shared logging policy must cover the actions required by every comparison. Given full access to the context, \citet[Theorem~3.2]{gupta} derive the optimal logging policy for the worker. A service may send the worker only a summary and retain the full history for the auditor. For any such summary, Theorem~\ref{thm:summary-cost} gives the sampling probabilities that minimize the variance of the audit score. We give the proofs in Appendix~\ref{app:proofs}.

\begin{theorem}[Cost of a summary]\label{thm:summary-cost}
Let $m_{w,a}(u)=\E[w(X)^2D_a(X)^2\mid U=u]$. Assume discrete actions and finite $\cost_w(U)$ in Eq.~\eqref{eq:cost}, as holds for a finite action set and bounded weights. For a fixed replay rule, we estimate the gain by averaging the score
\begin{equation}
 Z_w=w(X)\frac{D_J(X)(R-1/2)}{q(J\mid U)}.
 \label{eq:score}
\end{equation}
The score has mean $\theta_w$. Among the allowed designs, the minimum of $4\E Z_w^2$ is
\begin{equation}
 \cost_w(U)=\E_U\!\left[\left(\sum_a\sqrt{m_{w,a}(U)}\right)^2\right].
 \label{eq:cost}
\end{equation}
The optimal design uses $q(a\mid u)\propto\sqrt{m_{w,a}(u)}$ in each cell of positive weight. In all other cells, the worker may choose any executable action. With this design, the mean of $n$ independent scores has variance $(\cost_w(U)/4-\theta_w^2)/n$. For the information bound, assume a deterministic summary and finitely many contexts and actions, with known context probabilities. Fix the proposals, labels and sampling design, and let the Bernoulli means vary freely. When all means equal $1/2$, every regular locally unbiased estimator has variance at least $\cost_w(U)/(4n)$. Over all admissible fixed designs and regular estimators unbiased throughout this model, the sample mean under the square-root design attains the minimum worst-case variance $\cost_w(U)/(4n)$.
\end{theorem}

We hold the rule and baseline fixed, so changing the message affects only how precisely we can estimate their difference in value. The cost $\cost_w(U)$ determines the best precision of the centered score for any reward model. The worst-case result compares estimators across all reward models in the finite setting above. We can choose the sampling probabilities from the proposals, labels and their frequencies before collecting any live outcomes. For example, the worker may see the tool menu before it learns the proposals. Theorem~\ref{thm:summary-cost} gives the sampling cost for that menu, and Theorem~\ref{thm:lossless-summary} determines whether it provides full-history precision (Appendix~\ref{app:pair-proof}).

\begin{theorem}[Lossless summaries]\label{thm:lossless-summary}
Call a request active for a comparison if $w(X)\ne0$ and $A(X)\ne B(X)$. When the worker sees the full history, the cost is
\[
\cost_w(X)=4\E[w(X)^2\ind\{A\ne B\}].
\]
Assume active requests have positive probability. A message attains this cost exactly when the worker can determine the unordered candidate pair from the message alone on almost every active request. Inactive requests may share any message. A lossless design samples the two members of the identified pair with equal probability on active requests. For a deterministic summary in the finite model of Theorem~\ref{thm:summary-cost}, the same condition preserves the optimal worst-case variance.
\end{theorem}

Suppose two active requests share a message and the routers propose $a$ and $b$ on both. Replay may favor $a$ on the first and $b$ on the second. The worker can sample uniformly on both requests. The auditor recovers the label for each request when scoring its outcome. If the routers propose $a$ and $c$ on a third active request, a lossless message must distinguish it from the first two (Theorem~\ref{thm:lossless-summary}). Theorem~\ref{thm:summary-cost} quantifies the cost of using one message for all three.

Which requests are active depends on the comparison. Only labeled disagreements are active for $G_0$. A replay tie between different actions is active for $F-A$ because $F$ sometimes departs from $A$. A message can therefore preserve precision against uniform choice and lose precision against a fixed router. Sampling uniformly from the full pair covers all three comparisons. With a shorter message, a policy optimized for one comparison may never sample an action another comparison requires.

\paragraph{Choosing what to log.}
We group archived requests by the message the worker sees. On each active request, we add $w^2$ to the count for each proposed action. We divide each count by the total number of requests in the group, including inactive requests. Equation~\eqref{eq:cost} then gives the exact cost on this archive without using any terminal outcomes. If different active pairs share a message, we can check whether a field such as a tool argument distinguishes them. Appendix~\ref{app:unknown} describes how to use a pilot sample to choose a design for future requests.

Suppose all active requests share one message and have the same weight magnitude. If the only pairs are $\{a,b\}$ and $\{a,c\}$ and they occur equally often, the optimal design samples the shared action $a$ more often. Equation~\eqref{eq:cost} gives a cost ratio of $(1+\sqrt{2})^2/4$ relative to revealing the pair. For $K$ equally frequent disjoint pairs of equal weight magnitude, the ratio is $K$. Thus the cost of hiding the pair can differ between systems with the same disagreement rate.

\paragraph{Fixed-budget decisions.}
We fix the sample size and design before execution. Let $L$ bound $|Z_w|$, $B$ bound $|\theta_w|$, and $C$ bound $4\E Z_w^2$. Set $h=\log(2/\alpha)$ for $0<\alpha<1$. With probability at least $1-\alpha$, the sample mean differs from the true gain by at most $\epsilon_n$ \citep{blm}, where
\begin{equation}
 \epsilon_n=\sqrt{Ch/(2n)}+2(L+B)h/(3n).
 \label{eq:bern}
\end{equation}
We report a gain when $\bar Z_w>\epsilon_n$ and a loss when $\bar Z_w<-\epsilon_n$. Otherwise we leave the sign unresolved. To cover all three comparisons simultaneously, we use $\alpha/3$ for each. Positive lower bounds against both fixed routers certify $G_{\rm best}>0$. A negative upper bound against either router implies $G_{\rm best}<0$. An auditor who checks the estimate after each request can use a confidence sequence \citep{cs}. Appendix~\ref{app:unknown} explains how to choose the action probabilities and bound the second moment from an independent pilot sample.

\section{From a single decision to a trajectory}\label{sec:seq}
We consider episodes with up to $H$ decisions and one binary terminal outcome. Both routers may use the full history at each decision. If an episode ends early, we include a terminal symbol with zero local gain in each remaining history distribution. Let $g_h^0(x)$ denote the difference in live success probability between the proposals from routers $A$ and $B$ at stage $h$ and history $x$. We compute both probabilities under the same continuation policy $\pi_0$. Write $\ell_h(x)=s_h(x)g_h^0(x)/2$ for the local gain and $d_h^F$ for the distribution of histories reached by following $F$ through stage $h-1$. By the performance difference lemma \citep{kakade},
\begin{equation}
 V_P(F)-V_P(\pi_0)=\sum_{h=1}^H \E_{d_h^F}\ell_h(X).
 \label{eq:seq}
\end{equation}
In Eq.~\eqref{eq:seq}, we weight each recommendation by how often the replay rule reaches its history. To compare $F$ with a fixed router, we still follow $F$ before the audited decision, but use that router for the continuation. The weights are $(s_h-1)/2$ for router $A$ and $(s_h+1)/2$ for router $B$. Under $\pi_0$ we choose a router uniformly at each decision. Different routers can therefore start and finish an episode, whereas a single draw at the start commits the entire episode to one router.

\paragraph{Sampling and allocating stages.}
We independently draw a stage $h$ with known probability $\rho_h$, positive at every stage with nonzero cost, and follow $F$ through stage $h-1$. If the episode reaches stage $h$, we sample one action from $q$ and follow $\pi_0$ from the next decision onward. We assign a zero score if the episode ends before the sampled stage. The score $Z_{s_h/2}/\rho_h$ estimates the deployed gain in Eq.~\eqref{eq:seq} without bias. We execute every tool call in the live environment and record one terminal outcome per episode. At stage $h$, the lossless-summary criterion applies under $d_h^F$. For each stage, let $C_h$ be the optimal scaled second moment in Theorem~\ref{thm:summary-cost} under $d_h^F$ with $w=s_h/2$. With stage probabilities $\rho_h$, the overall scaled second moment is $\sum_{h:\rho_h>0} C_h/\rho_h$. When episodes cost the same and we know the stage designs, sampling stages in proportion to $\sqrt{C_h}$ attains the minimum $(\sum_h\sqrt{C_h})^2$. We may skip stages with zero cost and audit a late stage less often when it has few labeled disagreements.

\paragraph{Transferring a historical audit.}
If we average the same local gains over histories from an earlier policy $\pi_{\rm old}$, the historically weighted gain minus the deployed gain equals
\[
 \sum_h\big(\E_{d_h^{\rm old}}\ell_h-\E_{d_h^F}\ell_h\big).
\]
Historical frequencies can introduce error even when we know every local gain. The error vanishes if the policies visit histories at the same rates or if each stage has constant local gain across the histories whose visit rates change. Write $t_h$ for the total variation distance between historical and deployed history distributions at stage $h$. If $\ell_h$ lies in $[l_h,u_h]$ on their combined support, using historical frequencies changes the gain by at most $\sum_h t_h(u_h-l_h)$ in absolute value. A positive historical gain larger than this bound therefore remains positive at deployment. If the local gain depends only on the current state, the same bound applies to the state distributions. If historical data cover the deployed histories and we know their density ratios, we can reweight the stage scores. We retain the same action values and give greater weight to histories that deployment reaches more often.

\section{Experiments}\label{sec:closed}
\subsection{Request-level tool decisions}
\paragraph{Data, labels and metrics.}
We use archived model outputs for 1,053 requests in the Live Multiple category of the Berkeley Function Calling Leaderboard (BFCL v4) \citep{bfcl,bfclarchive}. We compare \qafull{} with \qbfull{} \citep{qwen30,qwen4}, and \lafull{} with \lb{} \citep{maverick,scout}. For each pair, we retain requests on which both models propose one function from the menu and give those requests equal weight (Table~\ref{tab:labels}). To assign a replay label, we find each proposed function's position in the visible menu and look up that position in the original, alphabetically sorted or reversed registry. Replay favors a proposal when only its position maps to the reference function and chooses uniformly on ties. We evaluate the resulting choices by function-name accuracy and by BFCL's abstract syntax tree (AST) metric, which checks both the name and the arguments of the selected call \citep{bfcl}.

\begin{table}[htbp]
\centering\small
\setlength{\tabcolsep}{3pt}
\begin{tabular*}{\textwidth}{@{\extracolsep{\fill}}lrrrrr@{\hspace{1.4em}}rrrrr@{}}
\toprule
 & \multicolumn{5}{c}{First pair (1,009 requests)} &
   \multicolumn{5}{c@{}}{Second pair (993 requests)}\\
\cmidrule(lr){2-6}\cmidrule(l){7-11}
Router $A$ & \multicolumn{5}{c}{\qa{}} & \multicolumn{5}{c@{}}{\la{}}\\
Router $B$ & \multicolumn{5}{c}{\qb{}} & \multicolumn{5}{c@{}}{\lb{}}\\
\midrule
 & \multicolumn{3}{c}{Preferred function} & \multicolumn{2}{c}{Gain} &
   \multicolumn{3}{c}{Preferred function} & \multicolumn{2}{c@{}}{Gain}\\
\cmidrule(lr){2-4}\cmidrule(lr){5-6}\cmidrule(lr){7-9}\cmidrule(l){10-11}
Registry & Better & Worse & Equal & Uniform & Best fixed &
           Better & Worse & Equal & Uniform & Best fixed\\
\midrule
Original &25&0&0&$+1.24$&$+1.09$&13&0&0&$+0.65$&$+0.60$\\
Sorted &9&12&2&$-0.15$&$-0.30$&4&6&1&$-0.10$&$-0.15$\\
Reversed &8&3&4&$+0.25$&$+0.10$&4&4&0&$0.00$&$-0.05$\\
\bottomrule
\end{tabular*}
\caption{Outcomes of explicit BFCL preferences and gains in function-name accuracy. Equal means both proposals receive the same grade.}
\label{tab:labels}
\end{table}

\paragraph{Routing accuracy.}
The original registry preserves menu order, so every explicit preference favors the correct function name. Sorting can assign a different function to the same position. In both registries, \la{} has one more correct name than \lb{}, yet the sorted registry favors the wrong proposal more often than the right one (Table~\ref{tab:labels}). The fixed-router ranking therefore conceals a loss from following the sorted labels. The choice of metric also affects the result. The original rule has higher function-name accuracy than either fixed Llama router but lower AST accuracy than \lb{}. The explicit preferences improve AST accuracy, but uniform tie-breaking can select the wrong arguments when both calls use the same function. When we resolve ties in favor of \lb{}, the rule also exceeds that router's AST accuracy (Appendix~\ref{app:baselines}).

We also use \lb{} to label the proposals of \qa{} and \qb{}, and \qb{} to label the Llama pair. We favor a proposal when it alone matches the third model's function choice. These labels improve function-name accuracy over uniform choice for both pairs. On AST accuracy, the rule exceeds the better fixed router for the Qwen pair and falls below it for the Llama pair.

\begin{figure}[!t]
\centering\includegraphics[width=0.92\textwidth]{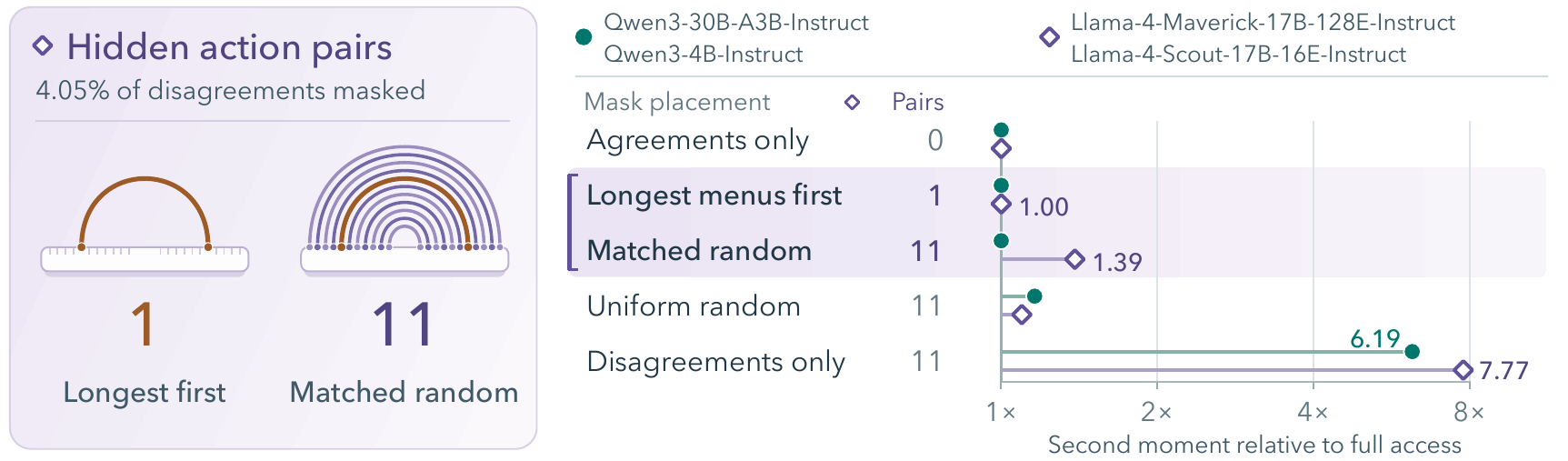}
\caption{BFCL audit cost relative to full access when each design hides 1\% of menus.}
\label{fig:loss}
\end{figure}

\paragraph{Audit precision.}
We sample one action per request to estimate the rule's gain in function-name accuracy over uniform choice. Both sampling designs use the same archived calls and reference answers, so they target the same gain. Giving the worker the ordered menu reduces root mean squared error (RMSE) at every budget we test (Figure~\ref{fig:power}). For both model pairs, the menu identifies the two functions on every disagreement where the sorted registry favors a proposal. The worker can then attain the full-context second moment in Theorem~\ref{thm:lossless-summary}. A worker who chooses before seeing the request sometimes samples a function that neither router proposes.

To audit the gap between the fixed routers, we count every disagreement in function name, including those on which replay abstains. We compare hiding the longest menus with hiding menus at random, matching the masking rates separately for agreements and disagreements. For the Llama routers, all disagreements with a masked long menu involve the same pair of functions, so the worker can still identify both candidates. Random masking hides several pairs and raises the second moment by 39\% relative to full access (Figure~\ref{fig:loss}). Both designs retain full precision for the Qwen pair because they hide only agreements.

\subsection{Reservation decisions}
We use a two-stage reservation task to isolate the effect of state visit frequencies on the value of replay. Router $A$ requests priority service and then uses a fallback, while router $B$ requests routine service and then redeems the lease. A priority lease expires with probability $p$ and a routine lease with probability $0.10$. For a ready lease, fallback and redemption succeed with live probabilities $(0.30,0.90)$, respectively. For an expired lease, the corresponding probabilities are $(0.90,0.10)$. Each episode ends in success or failure. In replay, we set the success probability for redeeming an expired lease to $0.98$ and keep all other rewards and transitions at their live values. We evaluate both first actions under a uniform continuation policy. Replay favors priority service when $p>0.10$ and recommends redemption in both lease states. In live execution, redemption is the better choice only while the lease is ready.

\begin{figure}[!t]
\centering
\begin{minipage}[c]{0.52\linewidth}
\centering
\includegraphics[width=\linewidth]{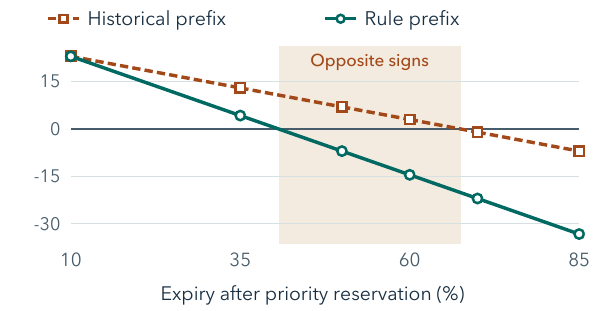}
\end{minipage}\hfill
\begin{minipage}[c]{0.45\linewidth}
\centering\small
\setlength{\tabcolsep}{3pt}
\renewcommand{\arraystretch}{1.22}
\begin{tabular}{@{}lrr@{}}
\toprule
Retail strategy & Success (\%) & Gain\\
\midrule
Uniform choice $\pi_0$ &29.78 &0.00\\
Follow replay $F$ &29.13 &$-0.65$\\
Always choose direct &29.57 &$-0.22$\\
Always choose verify &30.43 &$+0.65$\\
\midrule
Best observed path per task &32.17 &$+2.39$\\
\bottomrule
\end{tabular}
\end{minipage}

\begin{minipage}[t]{0.52\linewidth}
\caption{Reservation gain over uniform choice (percentage points) under historical and deployed visit frequencies.}
\label{fig:loop}
\end{minipage}\hfill
\begin{minipage}[t]{0.45\linewidth}
\makeatletter
\def\@captype{table}
\makeatother
\caption{Task success rate on 115 $\tau$-bench retail tasks with \qb{}. Gains are relative to uniform routing.}
\label{tab:retail-live}
\end{minipage}
\end{figure}

At $p=0.60$, historical visit frequencies predict a gain of $3.0$ percentage points over uniform choice. When we deploy the rule, its success rate is $14.5$ points below the same baseline (Figure~\ref{fig:loop}). The first recommendation sends more requests to priority service, so the agent more often encounters expired leases for which redemption is less likely to succeed than fallback. We hold the live action values fixed in both calculations and recover the deployed loss by reweighting the historical observations with the ratios of deployed to historical visit frequencies (Appendix~\ref{app:reservation}).

\subsection{Retail tool use}\label{sec:retail}
We use \qb{} as both the agent and the simulated customer on all 115 test tasks in $\tau$-bench retail \citep{tau,qwen4}. We ask the direct agent to handle the request immediately and the verification agent to check the order and the customer's constraints before changing the database. We use the same procedure to generate customer-facing messages under both prompts. At each of the first two disagreements along a path, we copy the state and execute both actions. Each branch generates its own tool results and customer replies. After the second disagreement, the direct agent completes the dialogue.

The same frozen model judges the two proposals using the public dialogue and a preview of each tool result or customer-facing message. We present the proposals in both orders and keep a preference only if the judge favors the same action twice. We grade each branch with the benchmark evaluator, weight branches by their routing probabilities, and average equally over tasks. We use these paired executions as a reference for the audit that observes one outcome per task.

\begin{figure}[!t]
\centering\includegraphics[width=\textwidth]{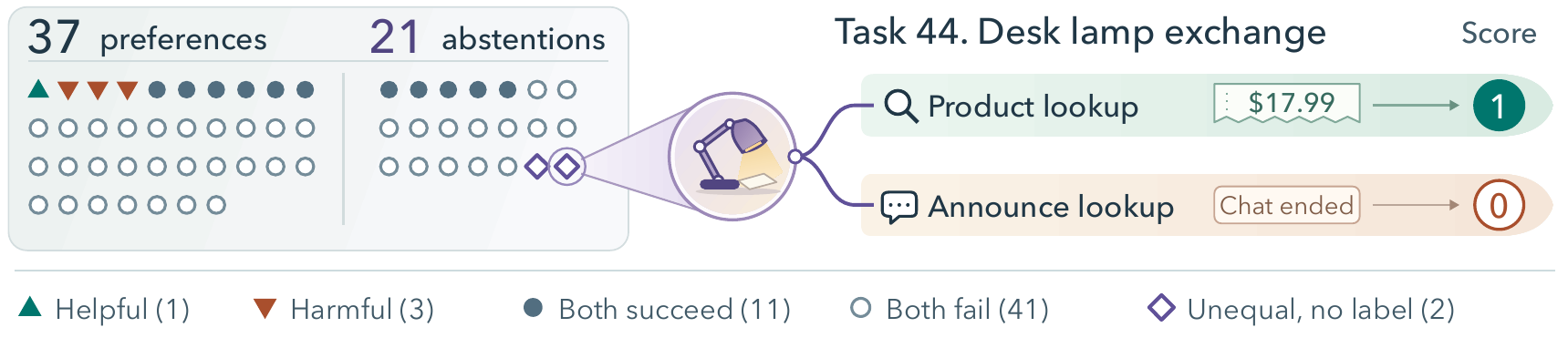}
\caption{Retail decisions with equal terminal grades and a refund lookup on which the judge abstains.}
\label{fig:retail-decisions}
\end{figure}

\paragraph{Value of the available choices.}
The judge consistently favors one proposal at 37 disagreements across the recorded trees (Figure~\ref{fig:retail-decisions}). Under the deployed rule, 32 of these disagreements have positive probability and enter the lossless-summary criterion. At 28 of those 32, both proposals have the same chance of success under the common continuation. When we follow replay, the success rate is slightly lower than under uniform choice (Table~\ref{tab:retail-live}). Even choosing the best observed path for each task would improve success by only 2.39 percentage points. A larger gain requires better proposals or a better continuation policy, particularly on tasks where every explored branch fails.

\paragraph{Decisions that change the outcome.}
When only one branch succeeds, we examine whether the public dialogue and tool previews helped the judge identify the better action. On task 44, a product lookup leads to an exchange and a reply that gives the required \$17.99 refund. If the agent only announces that it will check the price, the customer ends the conversation. The judge changes its vote when we reverse the previews, so replay chooses the lookup half the time. On task 30, the judge consistently favors an immediate reply that gives the tracking number for a different order. Looking up the order yields the correct number. In the first case, the judge misses a useful action by abstaining. In the second, it consistently recommends the action that leads to failure.

\paragraph{Visits and audit precision.}
Following replay makes a second disagreement less likely in retail. Every later branch whose frequency changes has zero signed local gain, so historical and deployed visit frequencies give the same gain for each task. The two experiments show why the effect of a shift in visits depends on the local gains at the affected states (Eq.~\eqref{eq:seq}). On each retail task, the stage audit recovers the paired-execution gain in expectation. We compare it with a whole-policy A/B test at the same budget of terminal outcomes. Across routing draws, the stage estimate varies less because it assigns zero weight to router agreements and replay ties. The A/B test counts the outcome of every assigned episode, including those in which both policies take the same actions. With one run per task, the standard deviation of the stage estimate still exceeds the observed gap in success rates. Appendix~\ref{app:retail-live} gives the calculation and the cross-model control.

\section{Conclusion}
We can estimate the gain from a fixed replay rule by observing one terminal outcome per request. Our estimator can match its best full-history precision exactly when the message identifies the unordered pair on almost every disagreement the comparison weights. We can recover the label later. The ordered BFCL menu preserves precision even when the model ranking hides the cost of following individual recommendations. Most consistent retail preferences concern actions with equal success probabilities. In the reservation task, changes in visit frequencies reverse the gain. An auditor can check which candidate pairs the worker can distinguish before execution and weight later decisions by how often the deployed rule reaches them.

\bibliography{references}
\bibliographystyle{plainnat}
\clearpage
\appendix
\section*{Appendix}
\section{Proofs of the audit results}\label{app:proofs}

\subsection{Gain over the three baselines}\label{app:gain-proof}
Write $\mu_A=\mu(X,A(X))$ and $\mu_B=\mu(X,B(X))$. A rule that selects router $A$ with probability $p(X)$ has conditional value $\mu_B+p(X)g(X)$. The replay rule uses $p=(1+s)/2$. Subtracting the value of uniform choice and taking expectations gives Eq.~\eqref{eq:gain}. For fixed routers $A$ and $B$, use $p=1$ and $p=0$ for the baseline. This gives
\begin{align*}
V_P(F)-V_P(A)&=\tfrac12(\E[sg]-\Delta_P),\\
V_P(F)-V_P(B)&=\tfrac12(\E[sg]+\Delta_P).
\end{align*}
The smaller difference is the gain over the better fixed router, which proves Eq.~\eqref{eq:best}. On a labeled request, $sg$ equals $|g|$ if the preferred action is better and $-|g|$ if it is worse. All other requests contribute zero. Hence $\E[sg]=M-2W$. When $M>0$, the gain over uniform choice is positive exactly when $W/M<1/2$. When $M=0$, that gain is zero.

\subsection{Proof of Theorem 1}\label{app:cost-proof}
Condition on $X=x$ and the realized message $U=u$. Write $q_a=q(a\mid u)$. The design covers every action with $w(x)D_a(x)\ne0$. The reward has conditional mean $\mu(x,a)$ when the worker chooses $a$. Averaging Eq.~\eqref{eq:score} over the action draw gives
\[
 \E[Z_w\mid X=x,U=u]=w(x)\sum_a D_a(x)\{\mu(x,a)-1/2\}.
\]
Each of the two indicators in $D_a$ sums to one over the actions. The centering term cancels and leaves $w(x)g(x)$, whose expectation is $\theta_w$. The binary outcome satisfies $(R-1/2)^2=1/4$ on every draw. We average first over the action given $(X,U)$ and then over requests and messages to obtain
\[
 4\E Z_w^2=\E_U\sum_a\frac{m_{w,a}(U)}{q(a\mid U)},
\]
where a term with zero numerator and denominator is zero. Fix a summary value $u$. Cauchy--Schwarz gives
\[
 \left(\sum_a\sqrt{m_{w,a}(u)}\right)^2
 \leq \sum_a\frac{m_{w,a}(u)}{q(a\mid u)}.
\]
A positive sum gives equality exactly when $q(a\mid u)$ is proportional to $\sqrt{m_{w,a}(u)}$ and assigns zero mass to unused actions. Any admissible design gives zero if the sum is zero. Averaging the minima over cells gives Eq.~\eqref{eq:cost} and the square-root allocation \citep{neyman}. The sample mean under this design has variance $(\cost_w(U)/4-\theta_w^2)/n$ for $n$ independent requests.

\paragraph{Information bound and worst-case variance.}
Take $U=f(X)$ and write $p_x=\Prb(X=x)$. Fix the known request distribution and a sampling design chosen independently of the reward means. Vary $\mu(x,a)$ separately for each context--action pair in the support. When all means equal $1/2$, the likelihood score for parameter $\mu(x,a)$ from one observation is $4\ind\{X=x,J=a\}(R-1/2)$. The Fisher information matrix is diagonal because each observation comes from a single cell. The diagonal entry for $(x,a)$ from $n$ independent observations is $4n p_x q(a\mid f(x))$. The derivative of $\theta_w$ with respect to $\mu(x,a)$ is $p_x w(x)D_a(x)$. By the information inequality \citep{rao}, the variance of any locally unbiased estimator is at least
\[
 \frac{1}{4n}\sum_{x,a}
 \frac{p_x w(x)^2D_a(x)^2}{q(a\mid f(x))}
 \ \geq\ \frac{\cost_w(U)}{4n}.
\]
The coverage condition gives zero derivative in cells that the design never samples. At the specified means we have $g=0$ on every request and hence $\theta_w=0$. The sample mean under the optimal design attains the bound at this point.

Now take the supremum over the Bernoulli means. For this design the variance at any mean vector is $(\cost_w(U)/4-\theta_w^2)/n$, so its worst-case variance is $\cost_w(U)/(4n)$. Every regular estimator that is unbiased throughout the model is locally unbiased at the point where all means equal $1/2$. Under any fixed design, its variance there is already at least $\cost_w(U)/(4n)$. This proves the worst-case claim. At a particular mean vector, the information bound instead contains $\mu(x,a)(1-\mu(x,a))$ in place of $1/4$ in each summand. For example, take $w=1$ and two equally likely contexts with the same pair $(a,b)$. If their success probabilities are $(0.5,0.1)$ and $(0.1,0.5)$, the allocation that minimizes this pointwise bound samples $a$ with probabilities $5/8$ and $3/8$, respectively, in proportion to the conditional standard deviations \citep{gupta}. A message that reveals only the pair gives both contexts the same allocation.

\subsection{Proof of Theorem 2}\label{app:pair-proof}
Put $I=\ind\{A(X)\ne B(X)\}$ and $b(u)=\E[w^2 I\mid U=u]$. With the full context, an active request has two endpoints and each contributes $w^2$ to the conditional masses. Its cost is $4w^2$. The full-context cost is therefore $4\E[w^2 I]$.

Fix a summary cell with $b(u)>0$ and set $p_a=m_{w,a}(u)/(2b(u))$. On an active request, each action occurs at most once among the two endpoints. Hence $m_{w,a}(u)\le b(u)$ and $\sum_a m_{w,a}(u)=2b(u)$. The $p_a$ sum to one and each lies in $[0,1/2]$. In this range $\sqrt{p_a}\ge\sqrt{2}\,p_a$, with equality only at $0$ and $1/2$. The cell cost satisfies
\[
 2b(u)\left(\sum_a\sqrt{p_a}\right)^2\ge4b(u).
\]
Equality requires exactly two endpoints of positive mass, so almost every active request in the cell uses that unordered pair. Conversely, when all active requests use the same pair, the two endpoints have equal mass and uniform sampling attains $4b(u)$. Cells with $b(u)=0$ contribute zero under either design. Every cell has nonnegative excess cost. Their average thus equals the full-context cost exactly when almost every cell with positive active mass attains equality.

\paragraph{Overlapping and disjoint pairs.}
In one cell with two equally frequent active pairs $\{a,b\}$ and $\{a,c\}$ of equal weight magnitude, the three endpoint masses are $b(u), b(u)/2, b(u)/2$. The cell cost is $b(u)(1+\sqrt{2})^2$. Dividing by $4b(u)$ gives the ratio in Section~\ref{sec:info}. For $K$ equally frequent, disjoint pairs of equal weight magnitude, each of the $2K$ endpoints has mass $b(u)/K$. Equation~\eqref{eq:cost} gives $4K b(u)$ and hence a ratio of $K$.

\subsection{Fixed-budget decisions}\label{app:budget-proof}
The centered score $Z_w-\theta_w$ has absolute value at most $L+B$ and variance at most $C/4$. We apply Bernstein's inequality \citep{blm} to both tails of its sample mean on independent requests. Taking $h=\log(2/\alpha)$ gives Eq.~\eqref{eq:bern} with failure probability at most $\alpha$. Using $\alpha/3$ in each comparison controls the joint failure probability by a union bound, even if we use the same requests for all three. When all three bounds hold, positive lower bounds against both fixed routers imply that $F$ beats the better router. A negative upper bound against either router implies that the better one beats $F$.

\subsection{Trajectory values and sampling costs}\label{app:trajectory-proof}
For $k=0,\ldots,H$, let $\pi^{(k)}$ follow $F$ for $k$ stages and $\pi_0$ thereafter. The policies $\pi^{(h)}$ and $\pi^{(h-1)}$ reach stage $h$ under the same history law $d_h^F$. At that stage they use different action probabilities and then share the $\pi_0$ continuation. The one-stage gain identity gives
\[
 V_P(\pi^{(h)})-V_P(\pi^{(h-1)})
 =\E_{d_h^F}\ell_h(X).
\]
Assigning a zero contribution to a stage after termination includes shorter episodes in the same identity. Summing over stages gives Eq.~\eqref{eq:seq} \citep{kakade}. If the baseline always uses router $A$ or $B$, use its policy as the common continuation and the corresponding weight from Appendix~\ref{app:gain-proof}.

Draw a stage $h$ independently with probability $\rho_h$, run the replay prefix and execute the one-outcome audit there. Write $Z_h$ for its score before dividing by $\rho_h$. Theorem~\ref{thm:summary-cost} gives $\E[Z_h\mid h]=\E_{d_h^F}\ell_h(X)$ and, with the optimal stage design, $4\E[Z_h^2\mid h]=C_h$. Averaging $Z_h/\rho_h$ over the draw recovers the sum of the stage gains. Its scaled second moment is $\sum_{h:\rho_h>0} C_h/\rho_h$. By Cauchy--Schwarz this sum is at least $(\sum_h\sqrt{C_h})^2$, with equality when $\rho_h$ is proportional to $\sqrt{C_h}$ on the stages of positive cost. A zero-cost stage has zero score almost surely and can be omitted. If all costs vanish, the gain is zero.

\paragraph{Historical visits.}
Replacing $d_h^F$ with $d_h^{\rm old}$ in Eq.~\eqref{eq:seq} changes how often each local gain enters the expectation. The absolute difference between the expectations of a function in $[l_h,u_h]$ under two distributions is at most their total variation distance times $u_h-l_h$. If $u_h>l_h$, we subtract $l_h$, divide by $u_h-l_h$ and apply the variational characterization of total variation to the resulting function in $[0,1]$. A constant contributes zero. Summing over stages gives $\sum_h t_h(u_h-l_h)$. If $\ell_h(x)=k_h(S_h(x))$ for a state $S_h$, both expectations equal the corresponding state averages of $k_h$. We may therefore use the distance between the induced state distributions at that stage. If $d_h^F$ is absolutely continuous with respect to $d_h^{\rm old}$, we can multiply each historical stage score by the known density ratio. This recovers the deployed expectation when we use the same live environment for the conditional audit and continuation.

\section{Audit design with a pilot sample}\label{app:unknown}
We can use an independent pilot sample to set the action probabilities in Section~\ref{sec:info}. We estimate how often each action appears in an active pair, weighting each request by $w^2$. We fix the replay rule, the summary and its $S$ cells. For each cell $u$, we choose a set $\mathcal A_u$ of at most $K$ executable actions that includes every possible active endpoint.

For each cell and action, define the joint mass
\[
 p_{ua}=\E[\ind\{U=u\}w(X)^2D_a(X)^2].
\]
Let $\widehat p_{ua}$ be its sample mean on $M$ independent requests from the audit population. The pilot uses the summaries, proposals and labels that define the comparison. For $|w|\leq 1$, each observation lies in $[0,1]$. Set
\[
 h_{ua}=\min\!\left\{1,\widehat p_{ua}
            +\sqrt{\frac{\log(SK/\eta)}{2M}}\right\}.
\]
Hoeffding's inequality and a union bound give $p_{ua}\le h_{ua}$ for every cell and action with probability at least $1-\eta$ \citep{hoeffding}. We then draw $a\in\mathcal A_u$ on fresh requests with probability $q(a\mid u)$ proportional to $\sqrt{h_{ua}}$. By Theorem~\ref{thm:summary-cost}, summing $p_{ua}/q(a\mid u)$ over all cells and their registered actions gives the scaled second moment. The simultaneous upper bounds on $p_{ua}$ give
\[
 4\E[Z_w^2\mid\text{pilot}]
 \leq C_{\rm safe}=\sum_u
       \left(\sum_a\sqrt{h_{ua}}\right)^2.
\]
We can now apply Eq.~\eqref{eq:bern} with $C=C_{\rm safe}$, $B=1$ and $L=1/(2q_{\min})$, where $q_{\min}$ is the smallest assigned probability. The resulting interval covers the target with probability at least $1-\eta-\alpha$ over the pilot sample and the audit.

\section{BFCL scoring and audit precision}\label{app:baselines}
We match the BFCL v4 function schemas, archived calls and official scores by request ID for all 1,053 Live Multiple requests \citep{bfcl,bfclarchive}. We check each proposed function name against the menu and reconstruct the binary AST scores from the official failure records. We recover the published number of correct calls for each model.

\paragraph{Absolute accuracy.}
Table~\ref{tab:absolute} reports function-name and AST accuracy on eligible requests. The Llama pair reaches 77.04\% AST accuracy when the original registry breaks ties in favor of \lb{}. Always using that router gives 76.33\%. We also score all 1,053 requests. We give invalid function names zero credit and choose uniformly if either router fails to propose a single valid function. The sorted rule still trails uniform choice on both metrics for both model pairs.

\begin{table}[htbp]
\centering
\begin{tabular}{@{}lrrrr@{}}
\toprule
 &\multicolumn{2}{c}{\textit{First pair}} &\multicolumn{2}{c}{\textit{Second pair}}\\
 &\multicolumn{2}{c}{$A$: \qa{}}&\multicolumn{2}{c}{$A$: \la{}}\\
 &\multicolumn{2}{c}{$B$: \qb{}}&\multicolumn{2}{c}{$B$: \lb{}}\\
\cmidrule(lr){2-3}\cmidrule(lr){4-5}
Rule &Name&AST&Name&AST\\
\midrule
Fixed $A$ &96.83&78.49&98.59&74.12\\
Fixed $B$ &96.53&79.19&98.49&76.33\\
Original &97.92&79.73&99.19&75.78\\
Sorted &96.53&78.64&98.44&75.13\\
Reversed &96.93&79.04&98.54&75.23\\
Third-model vote &97.22&79.24&98.69&75.38\\
\bottomrule
\end{tabular}
\caption{Function-name and AST accuracy (\%) on eligible BFCL requests.}\label{tab:absolute}
\end{table}

\begin{figure}[htb]
\centering\includegraphics[width=0.72\linewidth]{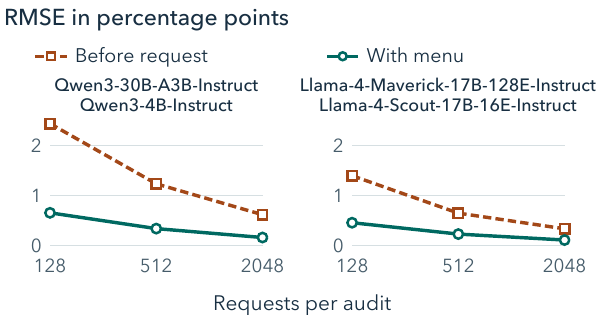}
\caption{RMSE of estimated gain over uniform choice by audit budget.}\label{fig:power}
\end{figure}

\paragraph{One-outcome audits.}
We use the sorted-registry labels and $w=s/2$ to compute the optimal sampling probabilities with and without access to the ordered menu (Figure~\ref{fig:power}). We verify that the expected score under each design equals the gain from direct evaluation. We draw scores with replacement at budgets of 128, 512 and 2,048 executions and calculate RMSE across 2,000 replicates at each budget (seed 20261125).

\paragraph{Menu masking.}
We use $w=1$ to measure the precision of the estimated gap between the fixed routers (Figure~\ref{fig:loss}). Let $d$ be the fraction of requests on which the routers propose different names. We integrate over the independent masking draw by splitting each request's probability mass between its original menu and a shared missing-menu symbol. We evaluate Eq.~\eqref{eq:cost} on the resulting cells and divide by the full-pair cost $4d$. This compares the centered scores that use the assigned probability $q(J\mid U)$. An auditor who knows the masking law can also compute the marginal action probability $\bar q(a\mid x)=\E[q(a\mid U)\mid X=x]$ after recovering the request. Since the mask leaves the reward law given $(X,J)$ unchanged, the information for $\mu(x,a)$ when all success probabilities equal $1/2$ is $4n p_x\bar q(a\mid x)$, where $p_x=\Prb(X=x)$. Our masking experiment measures precision for the score in Eq.~\eqref{eq:score}.

We hide the longest menus first. Menus of the cutoff length have the same masking probability, which we choose to hide 1\% of all menus in expectation. Let $t$ be the resulting fraction of masked disagreements. We set the random masking probabilities to $t$ for disagreements and $(0.01-dt)/(1-d)$ for agreements. The missing-menu cell receives a fraction $t$ of each active pair's mass. Equation~\eqref{eq:cost} then gives $(1-t)R_{\rm menu}+tR_{\rm blind}$ for the cost relative to full access. Here $R_{\rm menu}$ and $R_{\rm blind}$ use the intact menu and no menu, respectively. These ratios are $1$ and $10.54$ for the Llama pair. Substituting $t=4.05\%$ gives a cost ratio of $1.39$ for random masking.

\section{Two-stage reservation audit}\label{app:reservation}
The first preference in the faulty replay model contributes $0.05(0.10-p)$ when $p>0.10$ (Figure~\ref{fig:loop}). Let $e$ be the probability of reaching an expired lease. The second preference contributes $0.30-0.70e$. Uniform routing gives $e=(p+0.10)/2$, and following replay gives $e=p$. We obtain a historical gain of $0.27-0.40p$ and a deployed gain of $0.305-0.75p$. Their signs differ when $0.305/0.75<p<0.675$. The visit distributions coincide at $p=0.10$, so both calculations give the same gain. Restoring the live reward for an expired lease makes replay favor routine service at $p=0.60$ and choose the better second action in each state. The deployed gain then becomes positive.

\paragraph{Sampled audits.}
We run 500 audits of 8,192 episodes per method (Table~\ref{tab:closed}). For the stage audit, we draw a stage uniformly, run the specified prefix policy, sample either candidate with equal probability and finish under the uniform policy. The score equals $(2R-1)s_hD_J$ since $q=\rho_h=1/2$. For the A/B test, we randomly assign each episode to $F$ or $\pi_0$ with equal probability. We use $2R-1$ for episodes assigned to $F$ and its negative for those assigned to $\pi_0$. We report the mean and sample standard deviation (SD) across audits and compute RMSE against the exact deployed gain of $-14.50$ points.

\begin{table}[htbp]
\centering
\begin{tabular}{lrrr}
\toprule
Method & Mean gain & SD & RMSE\\
\midrule
Historical prefix & $+3.03$ & 1.08 & 17.57\\
Same logs, reweighted & $-14.48$ & 1.15 & 1.15\\
Rule prefix & $-14.58$ & 1.13 & 1.13\\
Direct policy A/B & $-14.42$ & 1.04 & 1.04\\
\bottomrule
\end{tabular}
\caption{Reservation gain estimates across 500 audits at $p=0.60$, in percentage points.}
\label{tab:closed}
\end{table}

At $p=0.60$, the full second-stage history includes the service request. Historical routing chooses priority service half the time, and replay always chooses it. Given the service request, both policies have the same lease transition. Their full-history total variation distance is therefore $0.50$, giving an upper bound of $0.50\times0.70=0.35$ on the gain error. The local gain depends only on whether the lease has expired. The expiry probability changes from $0.35$ to $0.60$, so the state distributions have distance $0.25$. The state bound of $0.25\times0.70=0.175$ equals the observed error. We reweight the same historical draws by $0.60/0.35$ for an expired lease and $0.40/0.65$ for a ready lease. The other methods use separate random streams from seed 20261125.

\paragraph{Fixed-router comparisons.}
We allocate 4,096 episodes to each fixed-router comparison at $p=0.60$ and use the corresponding router as the continuation policy in Eq.~\eqref{eq:seq}. Faulty replay loses to both fixed routers. Restoring the live reward reverses both comparisons.

\section{Live retail evaluation}\label{app:retail-live}
\paragraph{Tasks and decisions.}
We use 20 development tasks and all 115 test tasks from the retail domain of $\tau$-bench at commit 7362a17 \citep{tau}. We run \qb{} for the main experiment and add \qa{} for the cross-model control \citep{qwen4,qwen30}. We use Q4\_K\_M quantization for both models and run llama.cpp build b12359 on one RTX PRO 6000 Blackwell GPU with greedy decoding and seed 20261125. The agent observes the retail policy, 16 tool schemas, the public dialogue and full tool responses. The simulated customer also receives the private task instruction.

We compare the names and arguments of tool calls and treat speaking to the customer as one action shared by both prompts. The judge sees both previews without the routers' identities. We retain the first two and last twelve public messages when a history exceeds 14 messages. We display up to 1,100 characters of public text or tool responses and up to 1,400 characters of a candidate tool response. We mark omissions and preserve all recorded tool-call arguments. To evaluate a pair of proposals, we copy the database, dialogue and customer state before executing the two branches. We average over a uniform choice at the next disagreement to value each first-stage action. Each fixed strategy uses its designated prompt at both disagreements and then follows the common direct policy.

\paragraph{Task success.}
The official evaluator compares the final database with the reference state for 77 test tasks. It checks for all required strings in the agent's replies for the remaining 38. An episode ends when the customer stops or the agent transfers the request. We assign zero reward if the episode is still running after 30 agent decisions. We verify the tool responses and final database hashes and reproduce all 352 terminal rewards across both protocols and splits using the original evaluator and recorded replies.

We take the highest observed terminal reward on each task to compute the upper bound in Table~\ref{tab:retail-live}. We find a successful path on 37 tasks. Uniform routing succeeds on 34.25 tasks in expectation, so the best observed paths can gain at most $100(37-34.25)/115\approx 2.39$ percentage points.

Of the 37 labeled disagreements in the complete trees, 33 have zero local gain. Five of these lie on branches that replay never reaches. Among the 32 labeled disagreements that replay can reach, 28 have zero local gain, one favors the better action and three favor the worse action. Following replay changes the probability of reaching a second disagreement on eleven tasks. Every branch that gains or loses weight has zero signed local gain at that stage. Historical and deployed visit frequencies therefore give the same gain on each test task.

\paragraph{Variation across routing draws.}
Let $\delta_i=V_i(F)-V_i(\pi_0)$ and let $Z_i$ be the score from one episode on fixed task $i$. Independent randomization across $n$ tasks gives
\[
 \operatorname{Var}\!\left(\frac{1}{n}\sum_i Z_i\right)
   =\frac{\sum_i \E[Z_i^2]-\sum_i\delta_i^2}{n^2}.
\]
We enumerate the sampled stage, the prefix under $F$, the action draw and the uniform continuation. This gives $\E[Z_i]=\delta_i$ for every task. The stage audit assigns a score of magnitude one to sampled disagreements with a preference and zero otherwise, so $\sum_i\E[Z_i^2]=15.25$. The centered A/B score always has magnitude one, giving a sum of 115. Four tasks have nonzero gains and together give $\sum_i\delta_i^2=0.8125$. Substituting $n=115$ yields standard deviations of 3.30 and 9.29 percentage points for the stage audit and A/B test, respectively. Both values describe variation across routing draws on the same test tasks.

\paragraph{Cross-model control.}
We fixed the intervention point before examining test outcomes. We follow \qb{} with the direct prompt until the first proposed database write or decision 12, whichever comes first. We then request a second proposal from \qa{} with the same prompt. We keep \qb{} as the customer, judge and continuation policy and use it to generate customer-facing replies. We average over all test tasks, including those that end before the intervention. The models disagree on 14 tasks, and the judge consistently favors one model on seven. Both branches succeed on four of the 14 tasks and fail on the other ten.

\paragraph{Label and formatting checks.}
The rule still trails uniform choice when we use only the judge's vote with the direct candidate first. A proposed reply contains the literal text \mbox{\textless{}tool\_call\textgreater{}} on 15 test tasks. The environment treats this text as a message to the customer. Excluding these tasks in a post hoc check leaves a gain of $-0.50$ percentage points over uniform choice.

\end{document}